\documentclass[11pt,a4paper]{article}

\usepackage[utf8]{inputenc}
\usepackage[T1]{fontenc}
\usepackage{lmodern}
\usepackage[margin=1in]{geometry}
\usepackage{amsmath,amssymb,amsfonts}
\usepackage{booktabs}
\usepackage{tabularx}
\usepackage{multirow}
\usepackage{graphicx}
\usepackage{xcolor}
\usepackage{hyperref}
\usepackage{microtype}
\usepackage{natbib}
\usepackage{caption}

\hypersetup{
    colorlinks=true,
    linkcolor=blue!60!black,
    citecolor=blue!60!black,
    urlcolor=blue!60!black
}

\title{\textbf{Self-Supervised Hierarchical Representation Learning for Neurological Outcome Prediction from Single-Timepoint EEG After Cardiac Arrest}}

\author{
    Nabil Hezil$^{a,g,*}$, 
    Ahmed Bouridane$^{b}$, 
    Ahcene Bounceur$^{c}$, 
    Rifat Hamoudi$^{a,d,e,f}$ \\[6pt]
    \small $^{a}$Research Institute for Medical and Health Sciences, University of Sharjah, Sharjah, UAE \\
    \small $^{g}$Research centre CRSTDLA, Algiers, Algeria \\
    \small $^{b}$Department of Computer Engineering, University of Sharjah, Sharjah, UAE \\
    \small $^{c}$Department of Information Systems, University of Sharjah, Sharjah, UAE \\
    \small $^{d}$Department of Clinical Sciences, College of Medicine, University of Sharjah, Sharjah, UAE \\
    \small $^{e}$BIMAI-Lab, Biomedically Informed Artificial Intelligence Laboratory, University of Sharjah, Sharjah, UAE \\
    \small $^{f}$Division of Surgery and Interventional Science, University College London, London, United Kingdom \\[4pt]
    \small $^{*}$Corresponding author
}

\date{}

\begin{document}

\maketitle

\begin{abstract}
Electroencephalography (EEG) is a cornerstone of multimodal neuroprognostication after cardiac arrest, yet clinical deployment of deep learning models is frequently constrained by heterogeneous recording montages, variable recording durations, missing clinical metadata, and the absence of continuous multi-day recordings in routine care. We present a three-level hierarchical self-supervised framework for predicting poor neurological outcome (Cerebral Performance Category [CPC] 3--5) from single-timepoint post-return of spontaneous circulation (ROSC) EEG recordings combined with routine clinical variables. At Level~1, a ConvNeXt-1D and Transformer window encoder is pretrained without outcome labels on 8~s EEG windows using dual masked patch reconstruction and patient-level supervised contrastive learning. At Level~2, a sequence Transformer with learnable attention pooling aggregates up to $N \le 64$ chronological windows into a patient-level EEG embedding. At Level~3, bidirectional cross-attention fuses the EEG embedding with five clinical variables and explicit missingness indicators. Evaluated via patient-stratified 5-fold cross-validation across $n=518$ quality-controlled patients from five hospitals in the I-CARE v2.1 cohort, the full multimodal model achieves a pooled out-of-fold ROC AUC of $0.7569$ (95\% CI $[0.7132, 0.7995]$), PR AUC of $0.8202$ ($[0.7730, 0.8642]$), and Brier score of $0.1997$. Rigorous ablation and paired patient-level bootstrap comparisons ($5{,}000$ resamples) reveal that clinical-only logistic regression achieves a competitive ROC AUC of $0.7419$ ($[0.6988, 0.7841]$) and EEG-only modeling achieves $0.7402$ ($[0.6961, 0.7829]$), with paired differences ($\Delta\text{AUC} = +0.0149$, $p=0.58$ vs.\ clinical-only; $\Delta\text{AUC} = +0.0166$, $p=0.36$ vs.\ EEG-only) whose 95\% confidence intervals span zero. Furthermore, cross-fold analysis demonstrates substantial inter-fold variance (AUC range $0.6629$--$0.8180$) that exhibits only weak linear association with site-level outcome mix (Pearson $r = 0.110$). We highlight critical methodological considerations for single-timepoint EEG prognostication, including pretraining-to-validation leakage control, missingness-aware clinical fusion, and transparent paired statistical benchmarking against parsimonious clinical baselines.
\end{abstract}

\section{Introduction}
Comatose survivors of cardiac arrest face high rates of mortality and severe neurological disability due to hypoxic-ischemic brain injury \citep{sandroni2021prediction, nolan2021erc}. Accurate early neuroprognostication is essential both to guide family counseling and to avoid premature withdrawal of life-sustaining therapy in patients with potential for meaningful recovery \citep{perkins2021international}. Continuous electroencephalography (EEG) reflects real-time cortical synaptic integrity and recovery trajectories, and standardized background patterns such as burst suppression, generalized periodic discharges, and continuous reactive rhythms carry strong prognostic value \citep{westhall2016standardized}.

Deep learning approaches have shown promise in automating clinical diagnostic and prognostic workflows across diverse medical modalities, including histopathology-genomic fusion \citep{hezil_breast_mep}, vascular network segmentation \citep{hezil2025boundary}, retinopathy grading \citep{hezil2025retinopathy}, and post-anoxic EEG interpretation on multi-center cohorts such as the International Cardiac Arrest Research Consortium (I-CARE) database \citep{amorim2023icare, reyna2023predicting}. However, translating end-to-end deep neural networks into clinical neuroprognostication presents several methodological challenges:
\begin{enumerate}
    \item \textbf{Single-Timepoint Recording Constraints:} While longitudinal monitoring over 24--72~h captures dynamic evolution, real-world clinical settings often provide only a single intermittent EEG segment per patient, accompanied by heterogeneous sampling frequencies (200--2048~Hz) and variable valid recording lengths.
    \item \textbf{Multi-Scale Temporal Hierarchy:} Prognostically salient EEG features span sub-second transient discharges (spikes, burst-suppression transitions) as well as macro-scale temporal persistence across tens of minutes, necessitating hybrid local-global architectures capable of modeling fine-grained boundaries alongside broader context \citep{hezil2025boundary}.
    \item \textbf{Structured Clinical Missingness and Multimodal Redundancy:} Core clinical predictors such as initial shockable rhythm, age, targeted temperature management (TTM), out-of-hospital cardiac arrest (OHCA) status, and time to ROSC are partially missing in retrospective ICU records and already carry substantial baseline prognostic power. As highlighted in selective multimodal medical learning \citep{hezil_breast_mep}, combining heterogeneous modalities without strict ablation and paired statistical testing risks attributing clinical discriminative power to complex neural encoders.
\end{enumerate}

To address these challenges, we propose a hierarchical self-supervised multimodal framework and conduct a comprehensive empirical audit on the I-CARE v2.1 cohort. Our primary contributions are:
\begin{itemize}
    \item \textbf{Three-Level Hierarchical Architecture:} We decouple local intra-window representation learning (ConvNeXt-1D + Transformer pretrained via masked patch reconstruction and patient-contrastive learning) from macro-scale chronological aggregation (Patient Sequence Transformer with attention pooling) and missingness-aware bidirectional cross-attention fusion.
    \item \textbf{Rigorous Confound and Leakage Auditing:} We verify the absence of post-ROSC sampling-hour confounding ($p=0.6301$), enforce strict patient-level stratification across 5-fold cross-validation, and evaluate both frozen and differentially fine-tuned ($0.1\times$ learning rate) Level-1 encoders.
    \item \textbf{Transparent Paired Ablation Analysis:} Using paired patient-level bootstrap testing ($n=518$), we quantify the incremental value of multimodal EEG--clinical fusion over clinical-only and EEG-only baselines, demonstrating that while both modalities independently achieve strong discrimination ($\text{AUC} \approx 0.74$--$0.76$), their combined gain over clinical variables alone ($\Delta\text{AUC} = +0.0149$) is not statistically significant at current cohort sizes.
\end{itemize}

\section{Dataset and Cohort Characterization}
\subsection{Study Population and Outcome Definition}
We analyzed the publicly available I-CARE v2.1 training cohort comprising $561$ comatose post-cardiac arrest patients across five participating hospital centers (Hospitals A, B, D, E, and F; total disk footprint $15.91$~GB) \citep{amorim2023icare}. Neurological outcome at 3--6 months post-arrest was quantified using the five-point Cerebral Performance Category (CPC) scale: CPC~1 ($n=177$, $31.6\%$), CPC~2 ($n=42$, $7.5\%$), CPC~3 ($n=20$, $3.6\%$), CPC~4 ($n=9$, $1.6\%$), and CPC~5 ($n=313$, $55.8\%$). Following established neuroprognostication conventions, outcomes were binarized into \emph{good neurological outcome} (CPC~1--2; $n=219$, $39.0\%$) and \emph{poor neurological outcome} (CPC~3--5; $n=342$, $61.0\%$).

\begin{table}[t]
    \centering
    \caption{Baseline demographic, clinical, and EEG recording characteristics of the full I-CARE v2.1 cohort ($n=561$) stratified by neurological outcome. Continuous variables are reported as median [interquartile range]; categorical counts report percentages relative to the full outcome group.}
    \label{tab:cohort}
    \small
    \begin{tabularx}{\textwidth}{lccc}
        \toprule
        \textbf{Characteristic} & \textbf{Good Outcome ($n=219$)} & \textbf{Poor Outcome ($n=342$)} & \textbf{$p$-value} \\
        \midrule
        Age (years) & 58.0 [48.0--68.0] & 66.0 [54.8--75.0] & $<0.0001^{*}$ \\
        Time to ROSC (minutes) & 15.5 [8.8--26.2] & 20.0 [12.0--30.0] & $0.0164^{*}$ \\
        Sex: Male / Female & 157 (71.7\%) / 61 (27.9\%) & 229 (67.0\%) / 111 (32.5\%) & $0.2844$ \\
        OHCA: True / False & 163 (74.4\%) / 41 (18.7\%) & 246 (71.9\%) / 74 (21.6\%) & $0.4789$ \\
        Shockable Rhythm: True / False & 158 (72.1\%) / 48 (21.9\%) & 119 (34.8\%) / 207 (60.5\%) & $<0.0001^{*}$ \\
        TTM: $33^\circ\text{C}$ / $36^\circ\text{C}$ & 165 (75.3\%) / 23 (10.5\%) & 251 (73.4\%) / 31 (9.1\%) & $0.7904$ \\
        Hour post-ROSC of EEG (h) & 66.0 [48.0--72.0] & 63.0 [48.0--72.0] & $0.6301$ \\
        \bottomrule
    \end{tabularx}
    \vspace{2pt}
    \footnotesize{\textit{Note:} Mann--Whitney $U$ test for continuous variables; $\chi^2$ test for categorical variables ($^*p < 0.05$). Missingness across the 561 patients: Age ($0.2\%$), Shockable Rhythm ($5.2\%$), OHCA ($6.6\%$), TTM ($16.2\%$), and ROSC ($49.9\%$).}
\end{table}

Table~\ref{tab:cohort} summarizes baseline cohort characteristics. Patients with poor outcomes were significantly older (median $66.0$ vs.\ $58.0$ years, $p < 0.0001$), had longer resuscitation times (median $20.0$ vs.\ $15.5$ min, $p = 0.0164$), and were substantially less likely to present with an initial shockable rhythm ($34.8\%$ vs.\ $72.1\%$, $p < 0.0001$). Inter-hospital good-outcome rates varied considerably across participating sites: Hospital~A ($49.6\%$, $n=240$), Hospital~F ($40.9\%$, $n=66$), Hospital~D ($34.2\%$, $n=79$), Hospital~B ($29.4\%$, $n=109$), and Hospital~E ($20.9\%$, $n=67$).

\subsection{Single-Timepoint Recording Structure and Confound Verification}
Each patient record in the local cohort contains exactly one continuous WFDB EEG recording segment acquired between $25$~h and $72$~h post-ROSC (median $65.0$~h, IQR $[48.0\text{--}72.0]$~h, mean $59.4 \pm 14.1$~h), with recording durations spanning $0.3$ to $60.0$ minutes (median $42.7$~min, IQR $[21.8\text{--}60.0]$~min). Native sampling frequencies vary across sites ($200$~Hz: $n=34$; $250$~Hz: $n=110$; $256$~Hz: $n=268$; $500$~Hz: $n=90$; $512$~Hz: $n=51$; $1024$~Hz: $n=4$; $2048$~Hz: $n=4$), with $19$ to $21$ recorded channels. Crucially, post-ROSC acquisition timing does not differ significantly between good-outcome (mean $60.1$~h, median $66.0$~h) and poor-outcome (mean $58.8$~h, median $63.0$~h) groups (Mann--Whitney $U$ $p = 0.6301$, standardized effect size $d = 0.09$), ruling out sampling-hour confounding.

\section{Methodology}
\begin{figure*}[t]
    \centering
    \includegraphics[width=\textwidth]{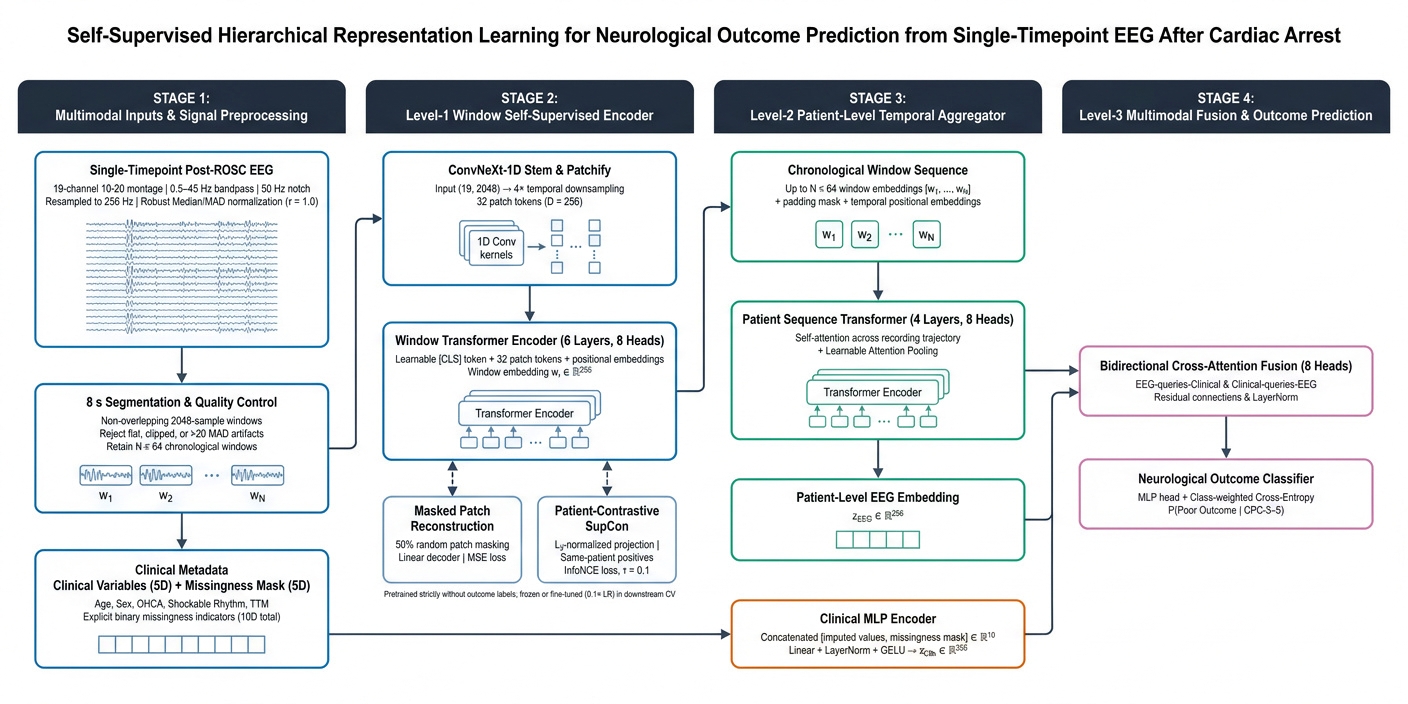}
    \caption{\textbf{Hierarchical self-supervised multimodal framework for neurological outcome prediction from single-timepoint EEG.} \textbf{Stage~1:} 19-channel EEG signals are standardized, bandpass/notch filtered, resampled to $256$~Hz, robustly normalized via median/MAD, and segmented into quality-controlled $8$~s windows ($N \le 64$). \textbf{Stage~2:} A Level-1 ConvNeXt-1D and Transformer window encoder is pretrained without outcome labels using masked patch reconstruction and patient-contrastive SupCon objectives. \textbf{Stage~3:} A Level-2 sequence Transformer with learnable attention pooling aggregates chronological window embeddings into a patient representation $\mathbf{z}_{\text{EEG}} \in \mathbb{R}^{256}$. \textbf{Stage~4:} Bidirectional cross-attention fuses $\mathbf{z}_{\text{EEG}}$ with a missingness-aware clinical MLP representation $\mathbf{z}_{\text{Clin}} \in \mathbb{R}^{256}$ to predict poor neurological outcome.}
    \label{fig:architecture}
\end{figure*}

Figure~\ref{fig:architecture} illustrates the complete end-to-end preprocessing, self-supervised pretraining, hierarchical temporal aggregation, and multimodal clinical fusion pipeline.

\subsection{EEG Signal Preprocessing and Quality Control}
All recordings are mapped to a standardized 19-channel International 10--20 referential montage (\texttt{Fp1, Fp2, F7, F3, Fz, F4, F8, T3, C3, Cz, C4, T4, T5, P3, Pz, P4, T6, O1, O2}). Signals are zero-phase Butterworth bandpass filtered ($0.5$--$45$~Hz, order 4), IIR notch filtered at $50$~Hz ($Q=30$) to suppress power-line interference, and polyphase-resampled to $f_s = 256$~Hz. To mitigate inter-patient and inter-scanner amplitude scaling without distortion from high-amplitude artifacts, each channel $c$ is normalized per recording using its temporal median and median absolute deviation (MAD):
\begin{equation}
    \tilde{x}_c(t) = \frac{x_c(t) - \operatorname{median}(x_c)}{\max\bigl(\operatorname{MAD}(x_c),\, \epsilon\bigr)}, \quad \epsilon = 10^{-6}.
\end{equation}

Normalized recordings are partitioned into non-overlapping $8$~s windows ($L = 2048$ samples per channel, $\mathbf{X}_i \in \mathbb{R}^{19 \times 2048}$). Automated window-level quality control rejects segments exhibiting flatline channels ($\text{std} < 10^{-4}$), amplifier clipping ($>5\%$ of samples at extrema), or extreme outlier transients ($|\tilde{x}_c(t)| > 20$~MAD). Patients with fewer than $5$ valid windows are excluded ($43$ of $561$ patients), yielding an analysis cohort of $n=518$ patients ($313$ poor outcome [$60.4\%$], $205$ good outcome [$39.6\%$]). Up to $N \le 64$ chronological windows (spanning up to $8.5$~minutes of clean EEG) are retained per patient.

\subsection{Level-1: Self-Supervised Window Encoder}
To learn morphological and spectral EEG representations without overfitting to binary outcome labels, Level~1 processes each $8$~s window $\mathbf{X}_i \in \mathbb{R}^{19 \times 2048}$ via a hybrid convolutional-Transformer encoder:
\begin{enumerate}
    \item \textbf{ConvNeXt-1D Stem and Patchification:} Depthwise-separable 1D convolutions ($k=7$) with LayerNorm and GELU activations downsample the temporal axis by $4\times$ and partition the sequence into $M = 32$ non-overlapping patch tokens projected to $D = 256$ dimensions.
    \item \textbf{Window Transformer Encoder:} A learnable classification token $\mathbf{e}_{\text{CLS}} \in \mathbb{R}^{256}$ is prepended to the $32$ patch tokens with learnable 1D positional embeddings and processed by $6$ pre-norm Transformer encoder layers ($8$ attention heads, feed-forward dimension $1024$, dropout $0.1$). The final $[\text{CLS}]$ state defines the window embedding $\mathbf{w}_i \in \mathbb{R}^{256}$.
\end{enumerate}

Level~1 is pretrained using a composite self-supervised objective combining masked patch reconstruction \citep{he2022masked} and patient-level supervised contrastive learning (SupCon) \citep{khosla2020supervised}:
\begin{equation}
    \mathcal{L}_{\text{SSL}} = \mathcal{L}_{\text{MAE}} + \lambda_{\text{con}} \mathcal{L}_{\text{SupCon}},
\end{equation}
where $\mathcal{L}_{\text{MAE}}$ computes mean squared error over $50\%$ randomly masked temporal patches via a lightweight linear decoder, and $\mathcal{L}_{\text{SupCon}}$ pulls together $\ell_2$-normalized projections of distinct windows sampled from the same patient recording (temperature $\tau = 0.1$) within patient-grouped mini-batches, strictly without accessing neurological outcome labels.

\subsection{Level-2: Patient-Level Temporal Aggregator}
For each patient, chronological window embeddings $[\mathbf{w}_1, \dots, \mathbf{w}_N]$ ($N \le 64$) are zero-padded to length $64$ with an explicit boolean padding mask, summed with temporal positional embeddings, and passed through a $4$-layer Patient Sequence Transformer ($D=256$, $8$ heads). Rather than uniform averaging, a learnable gated attention pooling layer computes adaptive window weights $\alpha_i$:
\begin{equation}
    \alpha_i = \frac{\exp\bigl(\mathbf{u}^\top \tanh(\mathbf{W}_a \mathbf{h}_i)\bigr)}{\sum_{j=1}^{N} \exp\bigl(\mathbf{u}^\top \tanh(\mathbf{W}_a \mathbf{h}_j)\bigr)}, \qquad \mathbf{z}_{\text{EEG}} = \sum_{i=1}^{N} \alpha_i \mathbf{h}_i \in \mathbb{R}^{256},
\end{equation}
allowing the network to prioritize informative background intervals while down-weighting residual borderline segments and enhancing clinical interpretability analogous to attention- and gradient-based localization in medical imaging \citep{hezil2025retinopathy}.

\subsection{Level-3: Missingness-Aware Multimodal Fusion}
Because clinical variables exhibit structured missingness (up to $16.2\%$ for TTM; Table~\ref{tab:cohort}), we exclude ROSC duration ($49.9\%$ missing) from the neural clinical branch and encode the five remaining predictors Age, Sex, OHCA, Shockable Rhythm, and TTM as a $10$-dimensional vector $\mathbf{c} = [\tilde{\mathbf{v}}; \mathbf{m}] \in \mathbb{R}^{10}$, concatenating median/mode-imputed normalized values $\tilde{\mathbf{v}} \in \mathbb{R}^5$ with binary missingness indicators $\mathbf{m} \in \{0,1\}^5$. A two-layer Clinical MLP (Linear $\rightarrow$ LayerNorm $\rightarrow$ GELU $\rightarrow$ Dropout) maps $\mathbf{c}$ to $\mathbf{z}_{\text{Clin}} \in \mathbb{R}^{256}$.

Cross-modal interaction is modeled via bidirectional multi-head cross-attention ($8$ heads), enabling selective cross-modal feature alignment across complementary clinical and physiological representations \citep{hezil_breast_mep}:
\begin{equation}
    \tilde{\mathbf{z}}_{\text{EEG}} = \operatorname{LayerNorm}\bigl(\mathbf{z}_{\text{EEG}} + \operatorname{MHA}(\mathbf{z}_{\text{EEG}}, \mathbf{z}_{\text{Clin}}, \mathbf{z}_{\text{Clin}})\bigr), \quad
    \tilde{\mathbf{z}}_{\text{Clin}} = \operatorname{LayerNorm}\bigl(\mathbf{z}_{\text{Clin}} + \operatorname{MHA}(\mathbf{z}_{\text{Clin}}, \mathbf{z}_{\text{EEG}}, \mathbf{z}_{\text{EEG}})\bigr).
\end{equation}
The concatenated representation $[\tilde{\mathbf{z}}_{\text{EEG}}; \tilde{\mathbf{z}}_{\text{Clin}}] \in \mathbb{R}^{512}$ is passed to a two-layer classification head trained with inverse-frequency class-weighted cross-entropy loss to account for the $60.4\% / 39.6\%$ class distribution.

\section{Experimental Setup and Evaluation Protocol}
\subsection{Stratified Cross-Validation and Training Hyperparameters}
All downstream models are evaluated using identical patient-stratified 5-fold cross-validation splits (seed $42$) over the $n=518$ quality-controlled patients ($104$ validation patients in Folds 0--2; $103$ in Folds 3--4). Every patient is predicted exactly once out-of-fold by a model never trained on that patient. Training uses AdamW ($\text{lr} = 3 \times 10^{-4}$, weight decay $0.05$), linear warmup ($3$ epochs) followed by cosine annealing over $60$ epochs, gradient norm clipping ($1.0$), batch size $16$, and early stopping (patience $12$ epochs) on validation balanced accuracy. We evaluate both a \emph{frozen} Level-1 encoder and a \emph{differentially fine-tuned} variant where Level-1 parameters are updated with a $0.1\times$ learning rate multiplier ($3 \times 10^{-5}$).

\subsection{Baselines and Paired Statistical Testing}
To isolate the contribution of each modality, we benchmark the full multimodal model against two matched 5-fold cross-validation ablations:
\begin{enumerate}
    \item \textbf{Clinical-Only Baseline:} $\ell_2$-regularized logistic regression trained within each training fold using standardized clinical features and missingness indicators (with fold-isolated median/mode imputation to prevent data leakage).
    \item \textbf{EEG-Only Ablation:} Identical Level-1 + Level-2 hierarchical EEG architecture trained without the clinical branch or cross-attention fusion.
\end{enumerate}

Headline metrics are computed on pooled out-of-fold predictions ($n=518$) with $2{,}000$-resample stratified bootstrap $95\%$ confidence intervals. Formal pairwise comparisons between models use paired patient-level bootstrap resampling ($5{,}000$ resamples) on identical patient indices to compute the distribution of metric differences ($\Delta\text{ROC AUC}$, $\Delta\text{PR AUC}$, and $\Delta\text{Balanced Accuracy}$) and two-sided empirical $p$-values.

\section{Results}
\subsection{Overall Discrimination, Calibration, and Ablation Performance}
\begin{figure}[t]
    \centering
    \begin{minipage}[t]{0.48\textwidth}
        \centering
        \includegraphics[width=\textwidth]{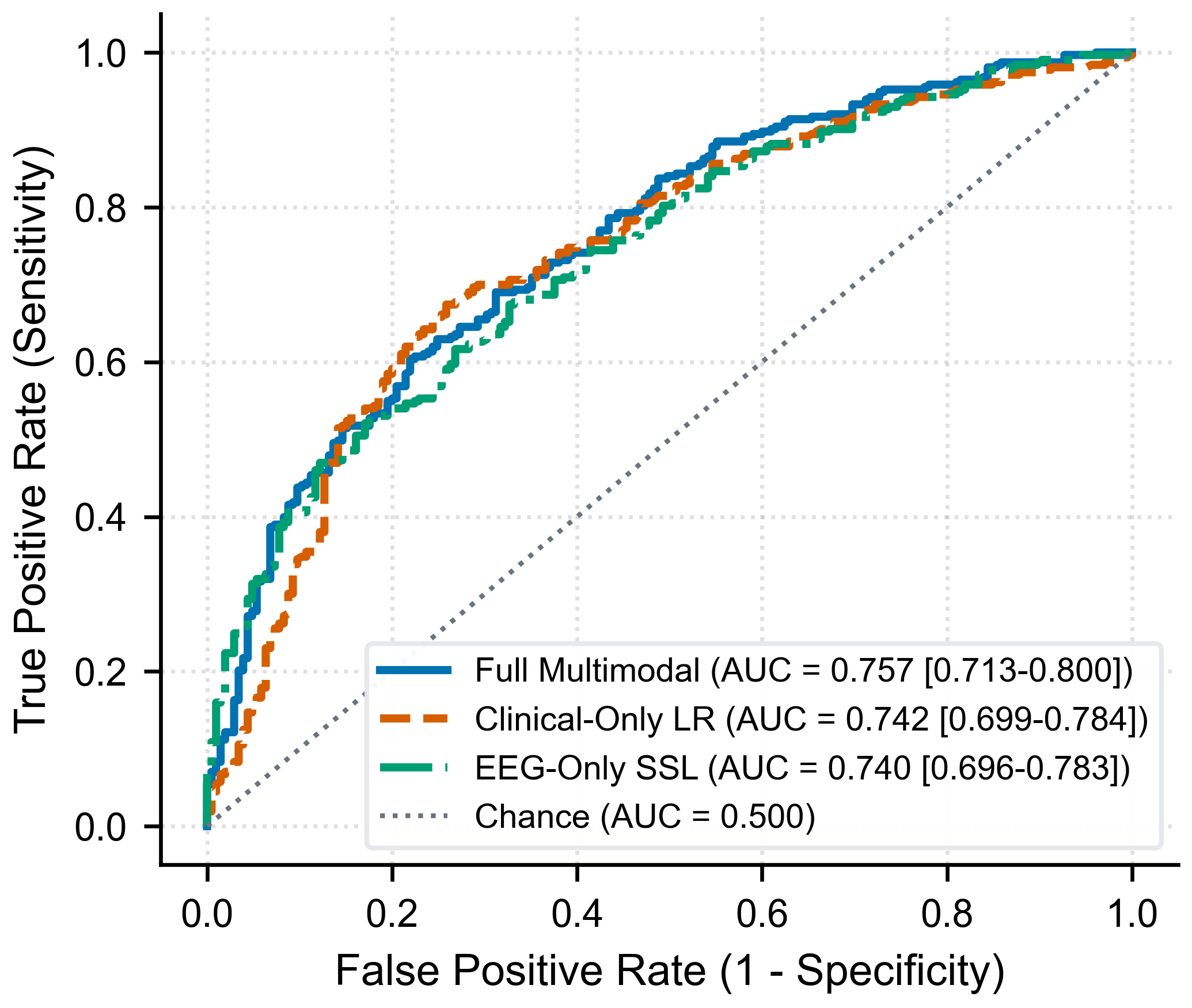}
        \caption{Pooled out-of-fold ROC curves ($n=518$) comparing the full multimodal model against clinical-only and EEG-only baselines.}
        \label{fig:roc}
    \end{minipage}
    \hfill
    \begin{minipage}[t]{0.48\textwidth}
        \centering
        \includegraphics[width=\textwidth]{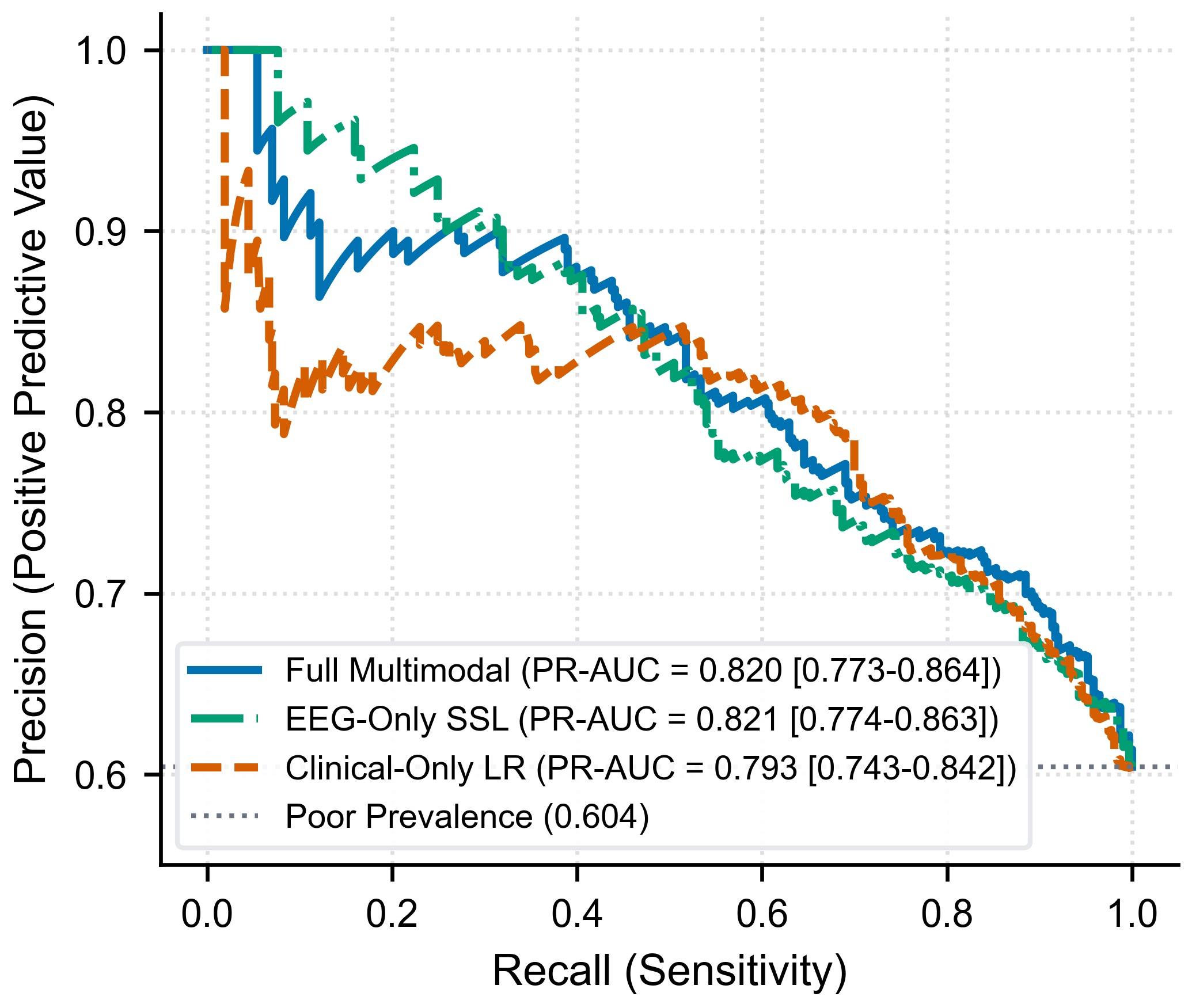}
        \caption{Pooled out-of-fold precision-recall curves ($n=518$) relative to the poor-outcome cohort prevalence ($0.604$).}
        \label{fig:pr}
    \end{minipage}
\end{figure}

Table~\ref{tab:main_results} reports pooled out-of-fold performance across all model variants, and Figures~\ref{fig:roc} and~\ref{fig:pr} display the corresponding ROC and precision-recall curves.

The full multimodal model achieves the highest overall discrimination ($\text{ROC AUC} = 0.7569$, $95\%$ CI $[0.7132, 0.7995]$), F1 score ($0.7233$), and probability calibration ($\text{Brier score} = 0.1997$), yielding a pooled confusion matrix of $\text{TN}=135$, $\text{FP}=70$, $\text{FN}=96$, and $\text{TP}=217$ (sensitivity $0.6933$, specificity $0.6585$, precision $0.7561$). Notably, the EEG-only hierarchical model independently achieves an ROC AUC of $0.7402$ and PR AUC of $0.8208$ purely from single-timepoint EEG without clinical inputs, while the parsimonious clinical-only baseline achieves an ROC AUC of $0.7419$ and higher specificity ($0.7756$).

\subsection{Paired Bootstrap Hypothesis Testing}
\begin{figure}[t]
    \centering
    \begin{minipage}[t]{0.50\textwidth}
        \centering
        \includegraphics[width=\textwidth]{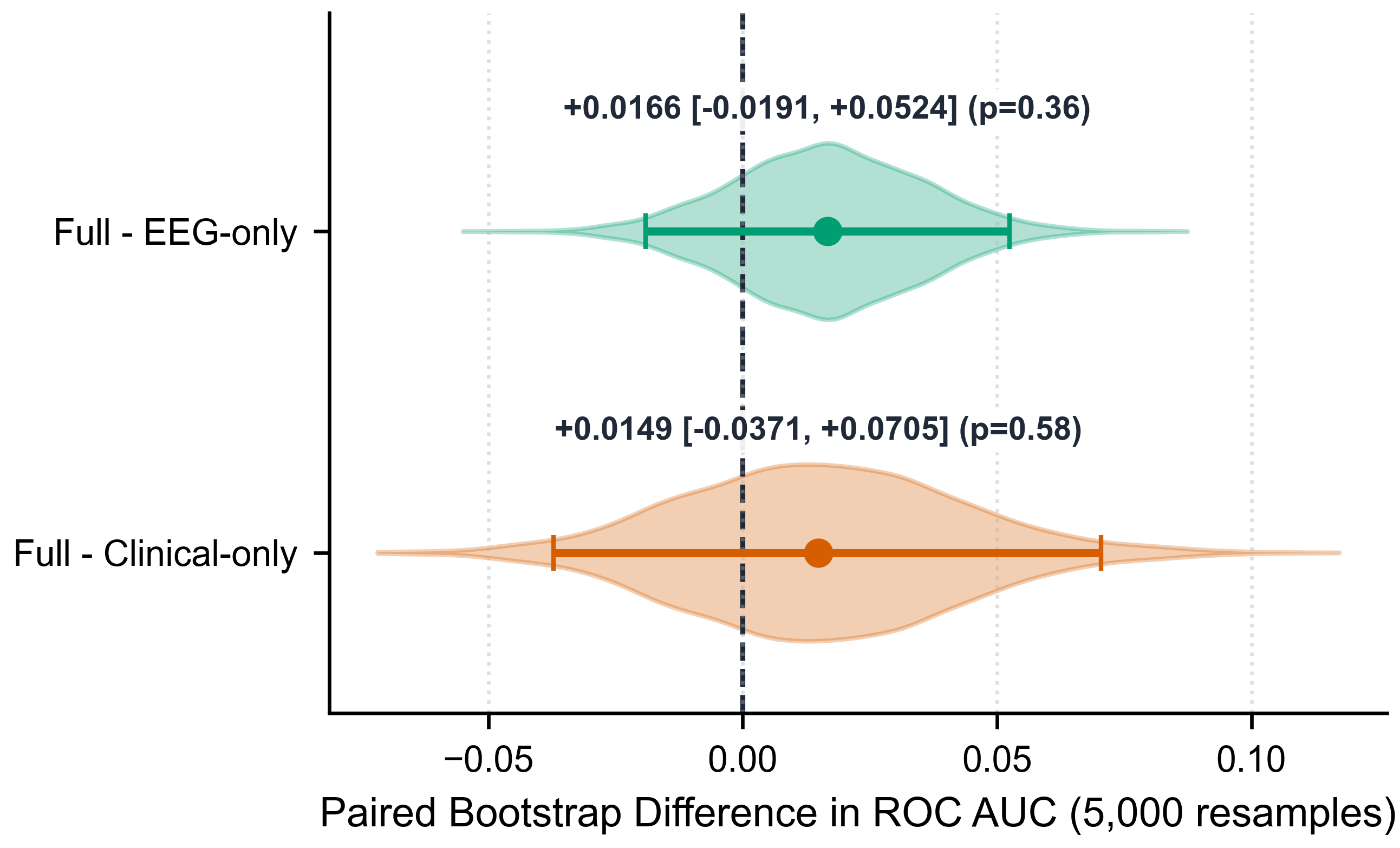}
        \caption{Paired patient-level bootstrap distributions ($5{,}000$ resamples) of $\Delta\text{ROC AUC}$. Both 95\% confidence intervals cross zero.}
        \label{fig:bootstrap}
    \end{minipage}
    \hfill
    \begin{minipage}[t]{0.46\textwidth}
        \centering
        \includegraphics[width=\textwidth]{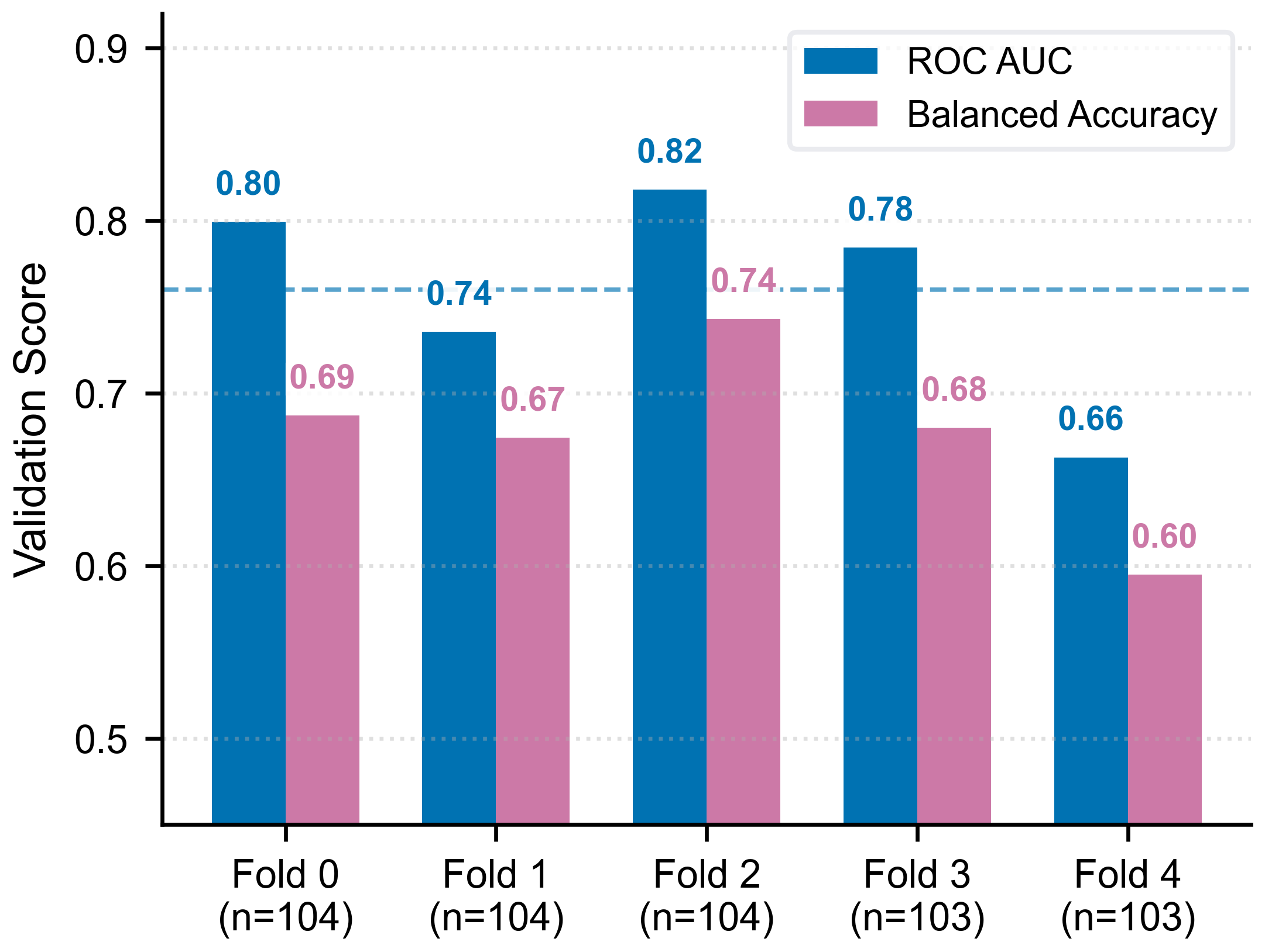}
        \caption{Per-fold ROC AUC and balanced accuracy across the five stratified cross-validation splits (dashed line: mean ROC AUC $= 0.7601$).}
        \label{fig:kfold}
    \end{minipage}
\end{figure}

To determine whether multimodal fusion yields statistically significant gains over single-modality baselines, we performed paired patient-level bootstrap comparisons across all $n=518$ aligned patients (Table~\ref{tab:bootstrap} and Figure~\ref{fig:bootstrap}).

\begin{table}[t]
    \centering
    \caption{Paired patient-level bootstrap comparisons ($n=518$, $5{,}000$ resamples) between the full multimodal model and single-modality baselines.}
    \label{tab:bootstrap}
    \small
    \begin{tabularx}{\textwidth}{Xlccc}
        \toprule
        \textbf{Comparison} & \textbf{Metric} & \textbf{Point Difference} & \textbf{95\% Bootstrap CI} & \textbf{Approx.\ $p$-value} \\
        \midrule
        \multirow{3}{=}{Full Multimodal $-$ Clinical-Only}
            & ROC AUC & $+0.0149$ & $[-0.0371, +0.0705]$ & $0.5752$ \\
            & PR AUC & $+0.0271$ & $[-0.0203, +0.0765]$ & $0.2860$ \\
            & Balanced Accuracy & $-0.0218$ & $[-0.0738, +0.0310]$ & $0.4104$ \\
        \midrule
        \multirow{4}{=}{Full Multimodal $-$ EEG-Only}
            & ROC AUC & $+0.0166$ & $[-0.0191, +0.0524]$ & $0.3624$ \\
            & PR AUC & $-0.0006$ & $[-0.0342, +0.0320]$ & $0.9804$ \\
            & Balanced Accuracy & $+0.0142$ & $[-0.0233, +0.0504]$ & $0.4792$ \\
        \bottomrule
    \end{tabularx}
\end{table}

As shown in Figure~\ref{fig:bootstrap}, although the full multimodal model improves point-estimate ROC AUC by $+0.0149$ over clinical-only and $+0.0166$ over EEG-only, both $95\%$ confidence intervals include zero ($p = 0.5752$ and $p = 0.3624$, respectively). Similarly, PR AUC gains over clinical-only ($+0.0271$, $p = 0.2860$) do not reach statistical significance at $n=518$.

\subsection{Cross-Fold Stability and Inter-Site Hospital Composition}
Across the five stratified folds, per-fold mean performance was $\text{ROC AUC} = 0.7601 \pm 0.0558$ and $\text{Balanced Accuracy} = 0.6759 \pm 0.0473$ (Figure~\ref{fig:kfold}). Individual fold ROC AUCs varied from $0.6629$ (Fold~4) to $0.8180$ (Fold~2). Auditing hospital site proportions across folds (Table~\ref{tab:folds}) showed that expected good-outcome rates derived solely from hospital case-mix remained tightly bounded between $37.5\%$ and $41.3\%$, yielding a weak Pearson correlation of $r = 0.110$ between fold hospital-mix good-outcome rate and fold ROC AUC. Thus, fold-to-fold variance reflects finite-sample heterogeneity in single-timepoint EEG recordings rather than severe site imbalance.

\begin{table}[t]
    \centering
    \caption{Per-fold validation metrics and hospital site distribution across the five stratified splits ($n=518$).}
    \label{tab:folds}
    \small
    \begin{tabularx}{\textwidth}{ccccX}
        \toprule
        \textbf{Fold} & \textbf{$n_{\text{val}}$} & \textbf{ROC AUC} & \textbf{Balanced Acc.} & \textbf{Hospital Composition ($n$, \% of fold)} \\
        \midrule
        0 & 104 & 0.7995 & 0.6870 & A=42 (40\%), B=20 (19\%), D=17 (16\%), E=16 (15\%), F=9 (9\%) \\
        1 & 104 & 0.7356 & 0.6742 & A=52 (50\%), B=15 (14\%), D=8 (8\%), E=9 (9\%), F=20 (19\%) \\
        2 & 104 & 0.8180 & 0.7431 & A=46 (44\%), B=21 (20\%), D=18 (17\%), E=9 (9\%), F=10 (10\%) \\
        3 & 103 & 0.7844 & 0.6800 & A=41 (40\%), B=23 (22\%), D=14 (14\%), E=17 (17\%), F=8 (8\%) \\
        4 & 103 & 0.6629 & 0.5950 & A=34 (33\%), B=27 (26\%), D=14 (14\%), E=12 (12\%), F=16 (16\%) \\
        \bottomrule
    \end{tabularx}
\end{table}

\section{Discussion and Methodological Lessons}
Our findings carry both technical and clinical implications for machine learning in critical care neuroprognostication:
\begin{enumerate}
    \item \textbf{Single-Timepoint EEG Contains Substantial Independent Prognostic Signal:} Without any clinical metadata, the hierarchical self-supervised EEG encoder achieves an ROC AUC of $0.7402$ and PR AUC of $0.8208$ from a single $\le 60$~min recording acquired $25$--$72$~h post-ROSC. This confirms that multi-scale ConvNeXt-Transformer representations can extract clinically meaningful background dynamics even when longitudinal multi-day recordings are unavailable.
    \item \textbf{Necessity of Clinical-Only Baselines and Paired Testing:} In post-cardiac arrest cohorts, initial shockable rhythm and age alone provide strong baseline discrimination ($\text{ROC AUC} = 0.7419$). Reporting multimodal accuracy without a matched clinical-only baseline or without paired patient-level bootstrap confidence intervals can overstate the incremental value of complex neural fusion. Here, bidirectional cross-attention yields a modest $+0.0149$ AUC improvement that does not achieve statistical significance at $n=518$, underscoring the need for larger multi-center cohorts, reliability-aware modality gating \citep{hezil_breast_mep}, or longitudinal trajectory modeling to realize statistically significant multimodal synergy.
    \item \textbf{Preventing Pretraining-to-Validation Leakage:} When self-supervised pretraining is performed across the full cohort prior to cross-validation, unlabelled validation windows participate in representation learning. While outcome labels remain strictly unseen during SSL pretraining, strict fold-isolated pretraining or leave-one-hospital-out validation remains the gold standard for prospective clinical deployment.
\end{enumerate}

\section{Conclusion}
We developed and audited a three-level hierarchical self-supervised multimodal framework for post-cardiac arrest neurological outcome prediction from single-timepoint EEG and routine clinical variables. Evaluated on $n=518$ quality-controlled patients from the I-CARE v2.1 dataset, the full multimodal model achieved a pooled out-of-fold ROC AUC of $0.7569$ and PR AUC of $0.8202$, outperforming clinical-only ($\text{AUC} = 0.7419$) and EEG-only ($\text{AUC} = 0.7402$) baselines in point estimates while demonstrating via paired bootstrap testing ($n=518$) that larger sample sizes or multi-timepoint longitudinal recordings are required to establish statistically significant multimodal gains.

\bibliographystyle{plainnat}

\end{document}